\documentclass[10pt,twocolumn,letterpaper]{article}

\usepackage[pagenumbers]{cvpr} %

\newcommand{\TODO}[1]{\textbf{\color{red}[TODO: #1]}}

\renewcommand{\paragraph}[1]{\par\vspace{2pt plus 1pt minus 1pt}\noindent\textbf{#1}\space\ignorespaces}

\usepackage{colortbl}   %
\usepackage{multirow}
\usepackage{makecell}
\usepackage{cuted}

\newcommand{\ourmethod}{Ours\xspace}
\newcommand{\eric}[1]{\textbf{\color{cyan}[Eric: #1]}}
\newcommand{\yasu}[1]{\textbf{\color{orange}[Yasu: #1]}}
\newif\ifshowstepnotes
\showstepnotestrue

\newcommand{\first}[1]{\textcolor{cyan}{\textbf{#1}}}
\newcommand{\second}[1]{\textcolor{orange}{#1}}
\newcommand{\oursrow}{}
\newcommand{\bestc}{\leavevmode\color{cyan}\bfseries}
\newcommand{\secondc}{\leavevmode\color{orange}}

\renewcommand{\TODO}[1]{}
\renewcommand{\eric}[1]{}
\renewcommand{\yasu}[1]{}
\showstepnotesfalse

\definecolor{cvprblue}{rgb}{0.21,0.49,0.74}
\usepackage[pagebackref,breaklinks,colorlinks,allcolors=cvprblue]{hyperref}

\def\confName{CVPR}
\def\confYear{2027}

\title{Latent Attention Models\\ Self-Supervised Representation Learning for Geometry Foundation Models}

\author{
Zhengqing Wang$^{1,2}$\hspace{1.5em}
Samuel Li$^{1}$\hspace{1.5em}
Pujith Kachana$^{1}$\hspace{1.5em}
Jiahui Huang$^{1}$\\[3pt]
Fuyang Zhang$^{1}$\hspace{1.5em}
Jiezhi Yang$^{1}$\hspace{1.5em}
Daniel Rebain$^{1}$\hspace{1.5em}
Prajwal Chidananda$^{1}$\\[3pt]
Saurabh Nair$^{1}$\hspace{1.5em}
Matthew Brown$^{1}$\hspace{1.5em}
Yasutaka Furukawa$^{1,2}$\\[6pt]
$^{1}$Wayve\hspace{2.5em}$^{2}$Simon Fraser University
}

\newcommand{\projectpage}{latent-attention.github.io}

\newcounter{arxivpage}
\renewcommand{\maketitlesupplementary}{%
  \setcounter{page}{\value{arxivpage}}%
  \twocolumn[\centering\Large\textbf{\thetitle}\\\vspace{0.5em}Supplementary Material\\\vspace{1.0em}]%
}

\begin{document}
\twocolumn[{%
\renewcommand\twocolumn[1][]{#1}%
\maketitle
\vspace{-8pt}%
\renewenvironment{strip}{}{}%
\begin{strip}
    \centering
    \includegraphics[width=\textwidth]{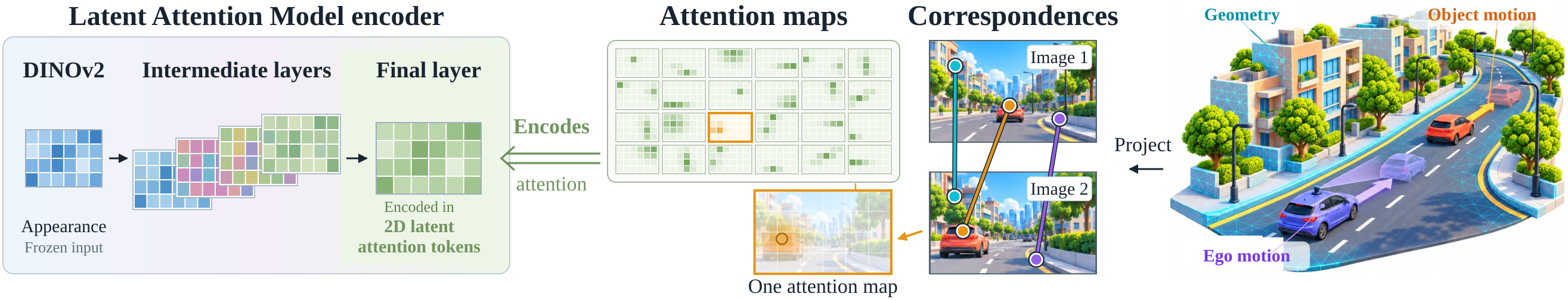}
    \captionsetup{hypcap=false}
    \captionof{figure}{\textbf{Latent Attention Models.}
    Scene geometry, object motion, and ego motion induce dense correspondences between video frames (right), which can be captured by cross-frame attention maps (center).
    Starting from frozen DINOv2 features, our encoder learns a gradation of representations whose final-layer latent tokens directly encode these attention maps, disentangled from appearance (left).}
    \label{fig:teaser}
\vspace{26pt}%
\end{strip}
\vspace{-18pt}%
}]
{\setlength{\parskip}{0pt}\begin{abstract}
We propose Latent Attention Models, a novel self-supervised learning method for geometry- and motion-focused representations disentangled from appearance in videos.
Going beyond latent action models (LAMs), we represent dense scene dynamics using a spatiotemporal array of latent tokens that directly encode the cross-frame attention maps computed in standard LAMs, thereby capturing dense correspondences.
To prevent appearance leakage, we introduce two key techniques: asymmetric latent spaces between inverse and forward dynamics models, and appearance-free KQ attention for structure-appearance disentanglement. Under controlled evaluation settings, our approach outperforms leading self-supervised methods on nearly all geometry and motion benchmarks. On Sintel Final, we achieve competitive optical flow accuracy against state-of-the-art UFM with $444\times$ fewer labeled training pairs, while reducing error by 29\% under matched supervision. For camera pose estimation, our approach outperforms all existing state-of-the-art methods, including VGGT-$\Omega$, on out-of-distribution hand-mounted camera videos. Our results position Latent Attention Models as a potential new paradigm for self-supervised representation learning focused on geometry and motion.
\ifdefined\projectpage See the project page for demos and more results: \href{https://\projectpage}{\projectpage}.\fi

\end{abstract}
}%
\section{Introduction}
\label{sec:intro}

Rich latent representations have driven breakthroughs in understanding text, images, and videos, and more recently in learning actions from observation. A similarly rich representation of scene dynamics could advance visual and physical AI, helping reconstruct and track dynamic 3D scenes, generate physically plausible video worlds, and guide robots and autonomous vehicles in complex environments. Learning such representations directly from unlabeled video would turn everyday observations into a scalable source of knowledge about the physical world.

This paper introduces Latent Attention Models,
a self-supervised learning framework for geometry-
and motion-focused representations disentangled
from appearance.
Our approach goes beyond latent action models,
which learn a compact representation of frame
transitions as a single token.
We instead represent dense scene dynamics using
a spatiotemporal array of latent tokens.
Our key insight is that the cross-frame attention maps
in the forward dynamics model specify where each
target-frame region obtains its content from a source
frame.
We design our architecture so that these attention
maps depend solely on the spatiotemporal latent tokens,
forcing the tokens to directly encode cross-frame
attention maps capturing dense correspondences.

The expanded representation introduces the
challenge of appearance leakage, where the inverse
dynamics model could pass target-frame appearance
to the forward dynamics model instead of learning
geometric correspondences.
We introduce two techniques to address this challenge.
First, \emph{asymmetric latent spaces} allow the
inverse dynamics model to operate on high-level
DINOv2 features while the forward dynamics model
reconstructs RGB pixels, discouraging shortcuts
through appearance transfer.
Second, we introduce \emph{appearance-free KQ attention}
for structure-appearance disentanglement~\cite{alaluf2024cross}.
Image appearance is fed only to the values, whereas
keys and queries receive no image features: keys are a
constant vector and queries come from the latent tokens.
This encourages the latent tokens to represent
correspondences rather than appearance.

We evaluate our approach on an extensive set of
geometry and motion tasks, including camera pose
estimation, optical flow, stereo and video depth,
2D and 3D point tracking, and
end-to-end driving.
With identical task heads and supervised data, it
ranks first in 11 of 14 evaluations against leading
self-supervised methods, including DINOv2, V-JEPA,
and VideoMAE.
Comparisons with state-of-the-art geometry
foundation models further show strong data
efficiency and out-of-distribution generalization.
On Sintel Final, we achieve competitive accuracy
against UFM using 62K labeled pairs versus 27.5M,
and reduce error by 29\% under matched supervision.
For camera pose estimation, we outperform
VGGT-$\Omega$ on out-of-distribution wrist-mounted
camera videos from DROID and RH20T.
The learned representations also transfer to
end-to-end driving, outperforming larger
vision-language-action models and driving models based on geometry foundation model-based planners on WOD-E2E and NAVSIM.
These results demonstrate the potential of
self-supervised geometry and motion representations
as a general foundation for physical AI.

\section{Related Work}
\label{sec:related}

\paragraph{Geometry Foundation Models.}
DUSt3R~\cite{wang2024dust3r} started the recent wave of geometry foundation models by directly regressing aligned 3D pointmaps from image pairs to recover scene structure and camera poses.
Subsequent works~\cite{wang2025vggt,wang2026vggt,wang2026pi,lin2025depth,li2025rig3r} remove post-inference optimization to regress multi-view geometry and poses in a single forward pass, while parallel works~\cite{xiao2025spatialtrackerv2,karhade2026any4d,zhang2026efficiently} extend this feed-forward paradigm to dynamic 4D reconstruction and 3D point tracking from video.
Beyond reconstruction, the representations learned by these models have also been adopted for embodied AI, including robotic manipulation~\cite{li2026spatialforcing} and autonomous driving~\cite{strong2026lfg,wang2026vggdrive}.
All of these geometry foundation models rely on dense 3D and 4D supervision from Structure-from-Motion, LiDAR, or synthetic rendering, which limits their scalability and generalization beyond labeled domains.
Instead, our latent attention model learns transferable geometry and motion representations directly from large-scale unlabeled videos.

\paragraph{Self-Supervised Learning.}
Recent advances in self-supervised learning (SSL) have enabled transferable representations across images and videos: MAE~\cite{he2022masked}, VideoMAE~\cite{tong2022videomae,wang2023videomae}, and 4DS~\cite{carreira2024scaling} reconstruct masked pixels, while DINO~\cite{caron2021emerging,oquab2023dinov2,simeoni2026dinov3} and V-JEPA~\cite{assran2025v,murlabadia2026vjepa21} learn robust visual representations for high-level image and video understanding tasks.
For 3D vision, CroCo~\cite{weinzaepfel2022croco,weinzaepfel2023croco} reconstructs a masked view from another view of a static scene.
However, these methods learn representations that are entangled with appearance, as their encoders must retain appearance cues to reconstruct or match image content.
In contrast, our approach learns geometry- and motion-focused representations disentangled from appearance by encoding cross-frame attention maps from unlabeled videos.

\paragraph{Latent Action Models.}
Genie~\cite{bruce2024genie} introduced latent action models to learn compact action representations from unlabeled video, pairing an inverse dynamics model that infers frame transitions with a forward model that predicts the next frame.
LAPA~\cite{ye2024latent} extends this paradigm to robot manipulation, while LA-Pose~\cite{wang2026lapose} repurposes latent actions for feed-forward camera pose estimation.
Because the inverse model observes the target frame, these methods compress each transition into a single token to prevent target appearance from leaking into the forward model.
While a single token suffices for a global action or camera ego-motion, it cannot capture dense scene dynamics.
Our Latent Attention Model instead expands the bottleneck into a spatiotemporal array of latent tokens while preventing appearance leakage through new architectural designs.

\section{Latent Attention Models}
\label{sec:method}
\begin{figure*}[t]
\centering
\includegraphics[width=\linewidth]{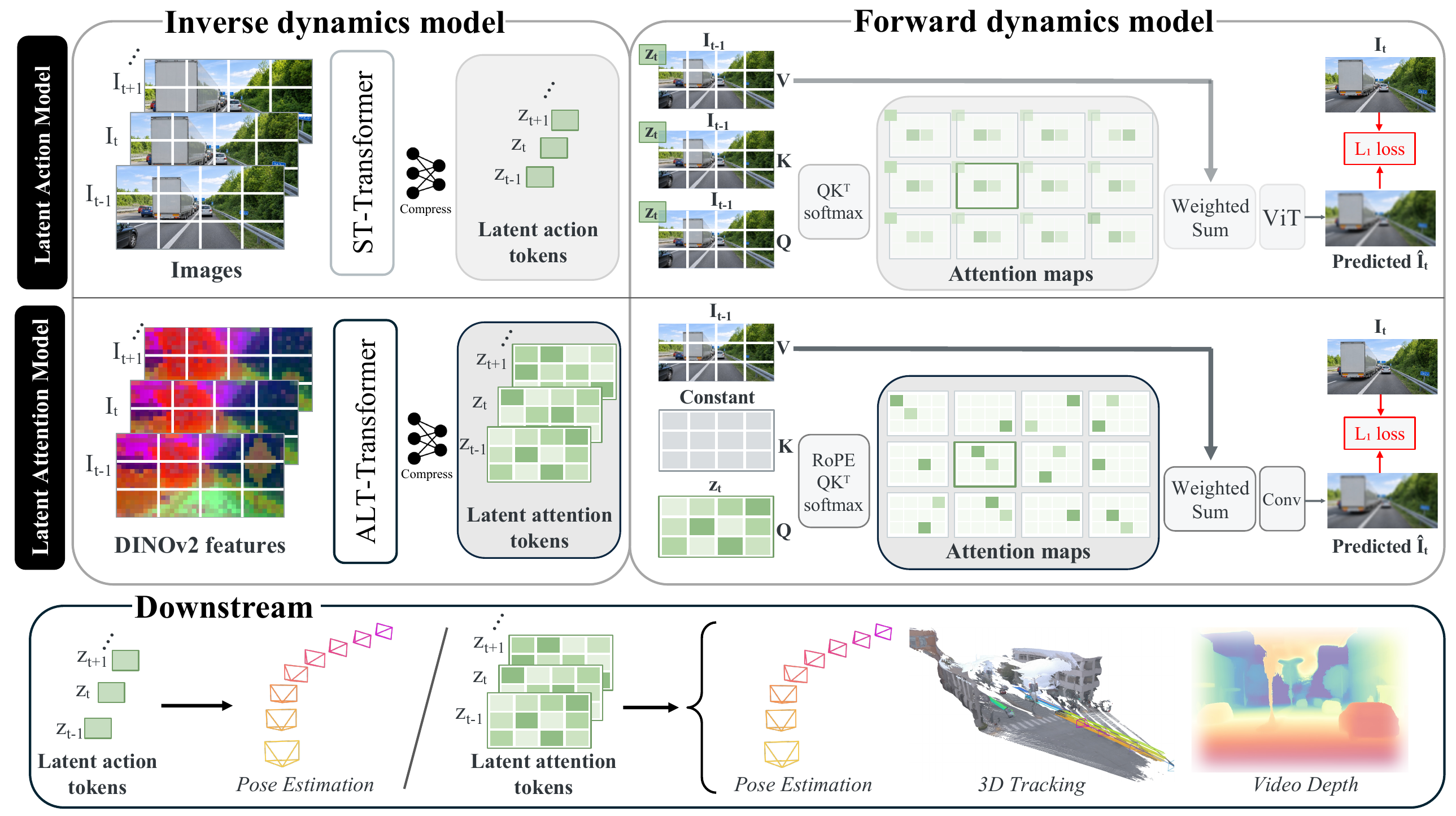}
\caption{\textbf{Architecture of Latent Attention Models.}
Unlike the Latent Action Model (top), which compresses each frame transition into a single action token $z_t$, our Latent Attention Model (middle) predicts a spatiotemporal grid of latent attention tokens $z_t$ to capture dense scene dynamics disentangled from appearance.
To prevent appearance leakage through this expanded bottleneck, we introduce two key designs:
(1)~\emph{asymmetric latent spaces}, where the inverse dynamics model (IDM) takes DINOv2 features while the forward dynamics model (FDM) encodes and reconstructs raw RGB; and
(2)~\emph{appearance-free KQ attention}, where queries $Q$ come solely from $z_t$ and keys $K$ are image-independent constant vectors with 2D RoPE, while the source frame $I_{t-1}$ supplies only values $V$.
For downstream transfer (bottom), while single-token latent actions only support global pose estimation, our representation supports both camera pose and dense tasks such as 3D tracking and video depth.}
\label{fig:method}
\end{figure*}

Latent Attention Models is a self-supervised method that learns geometry- and motion-focused representations disentangled from appearance in videos.
Our starting point is latent action models~\cite{bruce2024genie,ye2024latent,wang2026lapose}, where an inverse dynamics model (IDM) encodes frame transitions and a forward dynamics model (FDM) reconstructs a target frame from a source frame.
Our key insight is that the cross-frame attention maps in the FDM encode core scene dynamics---dense correspondences---while the source frame supplies appearance.
Our idea is to expand the single-token bottleneck into a spatiotemporal array of latent tokens and encode this attention information into them.

Expanding the bottleneck risks \emph{leakage}, where the IDM would pass target appearance to the FDM instead of learning correspondences.
We next detail the IDM (\cref{sec:method_idm}), the FDM with our two leakage-prevention designs (\cref{sec:method_fdm}), and training and downstream deployment (\cref{sec:method_transfer}).

\subsection{Inverse Dynamics Model}
\label{sec:method_idm}

Our IDM follows the general design of latent action models, but differs in two key ways (\cref{fig:method}).
First, instead of appending learnable action query tokens to produce a single token per frame, our transformer maps the input patch tokens directly into a spatiotemporal array of output latent tokens.
Second, we encode the input frames with a frozen \mbox{DINOv2} encoder~\cite{oquab2023dinov2}; the key requirement is not the specific choice of \mbox{DINOv2}, but that the input encoder of the IDM is distinct from the encoder of the FDM, forming asymmetric latent spaces (See \cref{sec:method_fdm} for more details).

\paragraph{Architecture details.}
Given an input video clip $\{I_t\}_{t=1}^{T}$ of $T$ frames with resolution $H \times W$, each frame $I_t$ is tokenized independently by a frozen DINOv2 ViT-L/14 with patch size $P = 14$ into a spatial grid of $H_p \times W_p$ patch tokens ($N_p = H_p W_p$, where $H_p = H / P$ and $W_p = W / P$), which a linear layer projects from $1024$ to $768$ channels.
Following VGGT~\cite{wang2025vggt}, the projected tokens across all frames ($T \times N_p \times 768$) are processed by a 12-layer alternating-attention transformer (16 heads with per-head query-key LayerNorm) that alternates between frame-wise self-attention over the $N_p$ tokens within each frame and global self-attention over all $T \cdot N_p$ tokens across the clip.
Following V-JEPA~2~\cite{assran2025v}, token positions are encoded with 3D Rotary Position Embeddings (3D RoPE)~\cite{su2024roformer}, which partition each head's channels across the vertical, horizontal, and temporal axes ($20$, $20$, and $8$ channels, with base $\theta = 256$).
We normalize $(y, x)$ patch coordinates to $[0, 15]$ along both spatial axes~\cite{murlabadia2026vjepa21} and apply temporal YaRN~\cite{peng2023yarn} to rescale temporal frequencies across clip lengths $T$, enabling the model to operate at arbitrary aspect ratios, resolutions, and sequence lengths.
Finally, each token is projected through a 64-D linear bottleneck to dimension $D = 512$, yielding the spatiotemporal array of latent tokens $\{z_t\}_{t=1}^{T}$ with $z_t \in \mathbb{R}^{N_p \times D}$.

\subsection{Forward Dynamics Model}
\label{sec:method_fdm}

The FDM is our core module, whose design departs the most from latent action models.
Standard latent action models require a deep transformer to decode a single action token into full-frame pixel changes (\cref{fig:method}, top).
In contrast, our full array of latent tokens $z_t$ is more expressive, allowing a lightweight FDM with a single cross-attention layer and a single head of dimension $D = 512$:
\begin{equation*}
    \hat{v}_p = \sum_{p'} A(p, p')\, v_{p'}, \quad A(p, p') = \text{softmax}_{p'}\big(q_p^\top k_{p'} / \sqrt{D}\big),
\end{equation*}
where $q_p$ is the query at target patch $p$, and $k_{p'}, v_{p'}$ are the key and value at source patch $p'$ with attention weight $A(p, p')$.
A convolutional decoder maps the attended tokens $\{\hat{v}_p\}$ to the reconstructed frame $\hat{I}_t$, trained with an $L_1$ loss $\|\hat{I}_t - I_t\|_1$ over adjacent frames.
We next detail two key designs to prevent appearance leakage.

\paragraph{Appearance-free KQ attention.}
In standard latent action models (\cref{fig:method}, top), the FDM feeds the source frame $I_{t-1}$ (with the action token $z_t$) into queries $Q$, keys $K$, and values $V$.
Inspired by cross-image attention for structure-appearance disentanglement in image generation~\cite{alaluf2024cross}, we introduce appearance-free attention that redesigns $Q, K,$ and $V$ to separate correspondence from appearance (\cref{fig:method}, middle).
Specifically, when reconstructing $I_t$ from a neighboring source frame ($I_{t-1}$ or $I_{t+1}$), the source frame supplies only the values $V = \{v_{p'}\}$.
The LayerNorm-normalized queries $q_p \in \mathbb{R}^{D}$ are projected solely from the latent tokens $z_t$ (using separate linear layers for $I_{t-1} \to I_t$ and $I_{t+1} \to I_t$). The keys $k_{p'} \in \mathbb{R}^{D}$ are a single normalized learnable vector constant across all $N_p$ source patches, independent of image content and position, with 2D RoPE applied to $Q$ and $K$.
Instead of a capacity bottleneck, the dot product $q_p^\top k_{p'}$ acts as an operational bottleneck that reduces $Q$ and $K$ to scalar attention weights $A(p, p')$, preventing $z_t$ from passing target appearance into $\hat{v}_p$.

\paragraph{Asymmetric latent spaces.}
Another key design is to use different image encoders in the IDM and FDM (\cref{fig:method}): while the IDM takes DINOv2 tokens, the FDM obtains source values $v_{p'}$ in RGB space by patchifying the source frame into non-overlapping $14 \times 14$ patches and projecting them to $D = 512$ dimensions, before reconstructing $\hat{I}_t$ in RGB space.
This further prevents appearance leakage because, to pass target-frame information to the FDM, the model must convert DINOv2 features into RGB pixels.

\subsection{Training and downstream deployment}
\label{sec:method_transfer}
\paragraph{Training.}
We pretrain our 475M-parameter latent attention model (304M frozen DINOv2-L and 171M IDM) on roughly 25,000 hours of 
unlabeled videos, including Sekai~\cite{li2025sekai}, SpatialVID~\cite{wang2025spatialvid}, EgoStandard and EgoPro~\cite{lightwheel2026egosuite}, DROID~\cite{khazatsky2024droid}, Something-Something~v2~\cite{goyal2017something}, YouTube videos, and in-house front-camera driving videos.
We also include common 3D datasets in pretraining using only their RGB frames (roughly 400 hours): Aria Digital Twin~\cite{pan2023aria}, BEDLAM~\cite{black2023bedlam,tesch2025bedlam2}, Dynamic Replica~\cite{karaev2023dynamicstereo}, EDEN~\cite{le2021eden}, Kubric~\cite{greff2022kubric}, Mid-Air~\cite{fonder2019midair}, MVS-Synth~\cite{huang2018deepmvs}, OmniWorld-Game~\cite{zhou2025omniworld}, PointOdyssey~\cite{zheng2023pointodyssey}, ScanNet~v2~\cite{dai2017scannet}, SynthVerse~\cite{zhao2026synthverse}, TartanAir~v2~\cite{wang2020tartanair}, Virtual KITTI~2~\cite{cabon2020virtual}, and WildRGB-D~\cite{xia2024rgbd} (see supplementary Sec.~6 for details).
We sample clips with frame strides between $0.1\text{ s}$ and $0.6\text{ s}$.
We train on 128 H100 GPUs in two stages: we first train on $T = 16$ clips for 80k steps (batch size 512, peak learning rate $10^{-4}$), sampling five aspect ratios at $740$ tokens per frame ($378\times 378$, $336\times 448$, $308\times 462$, $280\times 504$, and $266\times 532$), and then continue for 50k steps at learning rate $10^{-5}$ on variable clip lengths $T \in \{8, 16, 32, 48, 64\}$ (longest side $518\text{ px}$) with temporal YaRN.

\paragraph{Downstream deployment.}
We discard the FDM and attach a task head to the pretrained IDM.
Across the IDM, features form a gradation from the appearance-based DINOv2 input, through mixed intermediate representations built to solve the FDM task, to the final post-bottleneck layer where scene dynamics are disentangled from appearance.
To leverage this spectrum, downstream heads by default read four token streams (IDM layers $3, 6, 9,$ and post-bottleneck layer $12$; for depth tasks relying on monocular appearance priors, frozen DINOv2 tokens replace the post-bottleneck stream).
Each stream is normalized with LayerNorm, linearly projected to $768$ channels, concatenated, and fused by a linear layer and GELU into a $T \times H_p \times W_p \times 768$ representation.
Depending on the protocol, the backbone is frozen or fine-tuned with the task head.

\section{Experiments}
\label{sec:exp}

We first compare our backbone in a controlled setting with self-supervised image/video encoders using identical task heads and supervised labels across five geometry and motion tasks (\cref{sec:exp_ssl}).
Next, we compare against state-of-the-art (SOTA) supervised methods on optical flow (\cref{sec:exp_two_view}) and multi-frame camera pose estimation (\cref{sec:exp_multi_frame}).
Finally, we present ablation and scaling studies (\cref{sec:exp_ablation}) and evaluate downstream transfer to autonomous driving (\cref{sec:exp_driving}).
Also see the supplementary video.

\subsection{Controlled comparison with SSL methods}
\label{sec:exp_ssl}
\begin{table*}[t]
\centering
\caption{\textbf{Comparison with self-supervised models.} Every backbone is frozen and probed with the same task head, training data, and schedule across five tasks. $^\dagger$ denotes the probe training set; other columns evaluate cross-dataset transfer without task labels. TAv2: TartanAir~v2, MVS: MVS-Synth, PO: PointOdyssey, DR: Dynamic Replica, Kin.: Kinetics, PS: Panoptic Studio, DT: DriveTrack. \textcolor{cyan}{\textbf{Cyan}}/\textcolor{orange}{orange} denote best/second-best.}
\label{tab:ssl_frozen}
\small
\setlength{\tabcolsep}{2.2pt}
\newcolumntype{C}{>{\centering\arraybackslash}p{3.0em}}
\newcolumntype{W}{>{\centering\arraybackslash}p{4.1em}}
\newcolumntype{N}{>{\centering\arraybackslash}p{2.45em}}
\resizebox{\linewidth}{!}{%
\begin{tabular}{@{}lr|CCC|CCC|WNN|CC|CCC@{}}
\toprule
& & \multicolumn{3}{c|}{\makecell{Camera pose\\AUC@30~$\uparrow$}} & \multicolumn{3}{c|}{\makecell{Optical flow\\EPE~$\downarrow$}} & \multicolumn{3}{c|}{\makecell{Video depth\\AbsRel~$\downarrow$}} & \multicolumn{2}{c|}{\makecell{2D tracking\\$\delta_\text{avg}$~$\uparrow$}} & \multicolumn{3}{c}{\makecell{3D tracking\\APD~$\uparrow$}} \\
Method & Param & TAv2$^\dagger$ & MVS & DL3DV & PO$^\dagger$ & TAv2 & DR & ScanNet$^\dagger$ & Bonn & TUM & DAVIS & Kin. & ADT & PS & DT \\
\midrule
DINOv2-L~\cite{oquab2023dinov2} & 304M & 5.5 & 5.4 & 4.8 & 7.44 & 39.2 & 3.07 & .044 & \secondc .062 & .138 & 27.0 & 39.1 & .091 & .031 & \secondc .108 \\
V-JEPA 2-L~\cite{assran2025v} & 300M & 40.4 & 14.2 & 42.4 & 7.49 & 27.6 & 2.34 & .065 & .092 & .190 & 44.5 & 65.8 & .111 & .048 & .076 \\
V-JEPA 2-g~\cite{assran2025v} & 1,000M & 42.5 & 15.4 & 45.0 & 7.42 & 27.6 & 2.32 & .061 & .074 & .181 & 38.3 & 61.9 & .091 & .032 & .073 \\
V-JEPA 2.1-L~\cite{murlabadia2026vjepa21} & 300M & 76.9 & 31.1 & 70.4 & 5.40 & 11.8 & \secondc 1.95 & \bestc .039 & .074 & .128 & 54.7 & 71.1 & \secondc .204 & \secondc .069 & .095 \\
V-JEPA 2.1-g~\cite{murlabadia2026vjepa21} & 1,000M & 81.4 & 38.8 & 75.5 & \secondc 5.28 & 11.3 & \secondc 1.95 & \bestc .039 & .070 & \bestc .120 & 61.0 & 74.3 & .158 & \bestc .076 & .091 \\
VideoMAE-L~\cite{tong2022videomae} & 304M & 75.0 & 32.4 & 71.9 & 6.04 & 10.1 & 2.44 & .052 & .099 & .165 & 59.3 & 74.6 & .107 & .064 & .082 \\
VideoMAE V2-g~\cite{wang2023videomae} & 1,000M & \secondc 81.8 & \secondc 40.4 & \secondc 79.1 & 5.69 & \secondc 9.51 & 2.24 & .043 & .120 & .159 & \secondc 65.2 & \secondc 77.7 & .096 & .068 & .105 \\
\midrule
\ourmethod & 475M & \bestc 83.5 & \bestc 47.1 & \bestc 80.7 & \bestc 4.29 & \bestc 6.61 & \bestc 1.67 & \secondc .040 & \bestc .055 & \secondc .127 & \bestc 68.0 & \bestc 78.8 & \bestc .243 & .050 & \bestc .112 \\
\bottomrule
\end{tabular}}
\end{table*}

To directly evaluate our learned representations, we compare against self-supervised image and video encoders across five tasks in \cref{tab:ssl_frozen}: camera pose, optical flow, video depth, 2D tracking, and 3D tracking.
We benchmark against DINOv2~\cite{oquab2023dinov2}, VideoMAE~\cite{tong2022videomae}, VideoMAE~V2~\cite{wang2023videomae}, V-JEPA~2~\cite{assran2025v}, and V-JEPA~2.1~\cite{murlabadia2026vjepa21}.
We also compare with latent action models (which only support camera pose) and video generation models (which require a different protocol with fine-tuning) in supplementary Sec.~7, and with CroCo~v2~\cite{weinzaepfel2023croco} on stereo in supplementary Sec.~9.

\paragraph{Evaluation protocol.}
Every backbone is frozen and evaluated on the same non-overlapping 16-frame clips.
A probe extracts four normalized token streams ($1/4$, $1/2$, $3/4$ depth, and final layer), fuses them to 768 channels, and adds 3D sinusoidal position embeddings (\cref{sec:method_transfer}).
For each task and backbone, we train the same head for 20k steps on 8 H100 GPUs with AdamW and cosine decay from $10^{-4}$, or 30k for 3D tracking (see supplementary Sec.~8 for details):

\noindent $\bullet$ \textbf{Camera pose:} A learnable camera query per frame (with temporal position encoding) passes through four blocks that cross-attend (CA) to its own frame, cross-attend to all frames, and self-attend across the camera tokens to regress forward and backward relative poses between neighboring frames (translation and quaternion, $L_1$ loss). We train on TartanAir~v2~\cite{wang2020tartanair} and report $\text{AUC@30}$ on TartanAir~v2, MVS-Synth~\cite{huang2018deepmvs}, and DL3DV~\cite{ling2024dl3dv}.

\noindent $\bullet$ \textbf{Optical flow:} Two residual 3D-conv blocks regress forward and backward pixel displacements between neighboring frames, bilinearly upsampled to the input resolution and supervised at sparse ground-truth correspondences (from point tracks or chained consecutive-frame optical flows) with a robust loss~\cite{barron2019general}. We train on PointOdyssey~\cite{zheng2023pointodyssey} and report EPE on PointOdyssey, TartanAir~v2, and Dynamic Replica~\cite{karaev2023dynamicstereo}.

\noindent $\bullet$ \textbf{Video depth:} Four global self-attention (SA) blocks and a linear layer predict the depth of every pixel in each patch. We train on ScanNet~\cite{dai2017scannet} with a scale-invariant loss~\cite{wang2026pi} and report AbsRel after per-clip scale alignment on ScanNet, Bonn~\cite{palazzolo2019refusion}, and TUM RGB-D~\cite{sturm2012benchmark}.

\noindent $\bullet$ \textbf{2D tracking:} Four SA blocks over the fused video tokens and six CA blocks decode each query point into a 2D position and a visibility logit per frame ($L_1$ position loss and binary cross-entropy visibility loss). We train on SynthVerse~\cite{zhao2026synthverse} and report $\delta_{\text{avg}}$ on the first 16 frames of TAP-Vid~\cite{doersch2022tapvid} DAVIS and Kinetics under the query-first protocol.

\begin{table}[!t]
\centering
\caption{\textbf{Zero-shot optical flow on Sintel Final.} We report end-point error (EPE, $\downarrow$) on covisible pixels and the number of labeled training pairs. Baseline numbers are from UFM~\cite{zhang2025ufm}.}
\label{tab:flow_data_efficiency}
\small
\setlength{\tabcolsep}{8pt}
\begin{tabular}{@{}lrc@{}}
\toprule
Method & Labeled pairs & Sintel Final EPE~$\downarrow$ \\
\midrule
FlowFormer~\cite{huang2022flowformer} & 42K      & 7.39 \\
UniMatch~\cite{xu2023unifying}        & 42K      & 1.73 \\
SEA-RAFT~\cite{wang2024sea}           & 1,000K   & 2.24 \\
RoMa~\cite{edstedt2024roma}           & 230,000K & 2.13 \\
UFM-Full~\cite{zhang2025ufm}          & 27,500K  & \first{1.44} \\
\midrule
UFM-OF                                & 62K      & 2.16 \\
\oursrow \ourmethod                   & 62K      & \second{1.55} \\
\bottomrule
\end{tabular}
\end{table}

\begin{table*}[!t]
\centering
\caption{\textbf{Camera pose estimation.} We report Sim(3)-aligned absolute trajectory error \textit{(ATE, $\downarrow$)}, relative translation error \textit{(RPE-T, $\downarrow$)}, and relative rotation error in degrees \textit{(RPE-R, $\downarrow$)} on Sintel, ScanNet, DROID, EgoDemo, and RH20T, and area under the cumulative error curve at $30^\circ$ \textit{(AUC@30, $\uparrow$)} on RE10K. ATE and RPE-T are in cm for DROID, EgoDemo, and RH20T. All baselines are evaluated from their public checkpoints through the same pipeline. $^\ddagger$Evaluated in sequential rather than random frame order.}
\label{tab:pose}
\small
\setlength{\tabcolsep}{4pt}
\resizebox{\linewidth}{!}{%
\begin{tabular}{@{}lccccccc|ccccccccc@{}}
\toprule
& \multicolumn{7}{c|}{In-distribution} & \multicolumn{9}{c}{Out-of-distribution} \\
\cmidrule(lr){2-8} \cmidrule(l){9-17}
& \multicolumn{3}{c}{Sintel} & \multicolumn{3}{c}{ScanNet} & RE10K & \multicolumn{3}{c}{DROID} & \multicolumn{3}{c}{EgoDemo} & \multicolumn{3}{c}{RH20T} \\
\cmidrule(lr){2-4} \cmidrule(lr){5-7} \cmidrule(lr){8-8} \cmidrule(lr){9-11} \cmidrule(lr){12-14} \cmidrule(l){15-17}
Method & ATE & RPE-T & RPE-R & ATE & RPE-T & RPE-R & AUC@30 & ATE & RPE-T & RPE-R & ATE & RPE-T & RPE-R & ATE & RPE-T & RPE-R \\
\midrule
VGGT~\cite{wang2025vggt} & 0.169 & 0.060 & 0.684 & 0.034 & 0.015 & 0.388 & 77.4 & 1.62 & 1.70 & 1.62 & 2.45 & 2.36 & 3.33 & 1.55 & 1.42 & 1.67 \\
DA3-Giant~\cite{lin2025depth} & 0.152 & 0.054 & 0.376 & \secondc 0.033 & \secondc 0.013 & 0.370 & 88.4 & 1.37 & 1.32 & 1.28 & 2.41 & 2.29 & 3.33 & \secondc 1.09 & \secondc 1.07 & \secondc 1.46 \\
$\pi^3$~\cite{wang2026pi} & \secondc 0.075 & 0.040 & \secondc 0.291 & \bestc 0.030 & \secondc 0.013 & \secondc 0.346 & 87.2 & 1.30 & 1.25 & 1.31 & 2.00 & \secondc 1.83 & \secondc 3.16 & 1.19 & 1.21 & 1.67 \\
Any4D~\cite{karhade2026any4d} & 0.210 & 0.119 & 3.410 & 0.073 & 0.036 & 1.096 & 72.3 & 3.20 & 2.81 & 3.79 & 4.57 & 4.13 & 6.38 & 1.75 & 1.68 & 3.23 \\
SpatialTrackerV2~\cite{xiao2025spatialtrackerv2} & 0.118 & 0.041 & 0.451 & 0.038 & 0.015 & 0.402 & 87.8 & 1.11 & 1.11 & 1.36 & 2.28 & 2.22 & 3.47 & 1.25 & 1.14 & 1.60 \\
VGGT-$\Omega$~\cite{wang2026vggt} & \bestc 0.028 & \bestc 0.016 & \bestc 0.133 & 0.034 & 0.014 & 0.377 & \secondc 88.8 & \secondc 1.08 & \secondc 1.01 & \secondc 1.17 & \secondc 1.93 & 1.85 & \bestc 3.14 & 1.17 & 1.11 & 1.48 \\
\midrule
\ourmethod & 0.086 & \secondc 0.020 & 0.306 & 0.035 & \bestc 0.011 & \bestc 0.343 & \bestc 89.7$^\ddagger$ & \bestc 0.95 & \bestc 0.80 & \bestc 1.16 & \bestc 1.61 & \bestc 1.35 & 3.28 & \bestc 0.86 & \bestc 0.87 & \bestc 1.39 \\
\bottomrule
\end{tabular}}
\vspace{8pt}
\captionsetup{type=figure}
\includegraphics[width=\textwidth]{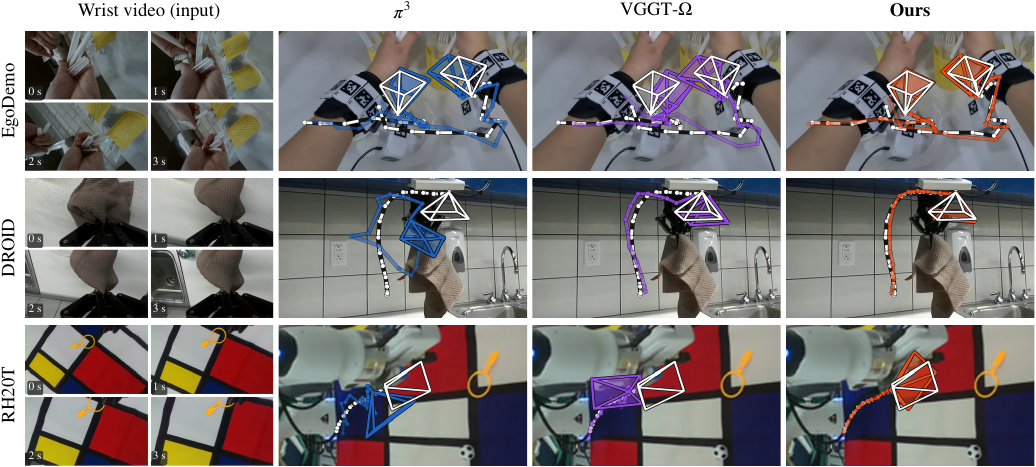}
\caption{\textbf{Out-of-distribution camera pose estimation results.}
Predicted 16-frame wrist-camera trajectories of $\pi^3$ (blue), VGGT-$\Omega$ (purple), and \ourmethod (orange) compared against the ground truth (white, dashed), projected onto another camera view for visualization.}
\label{fig:pose_qual}

\end{table*}

\noindent $\bullet$ \textbf{3D tracking:} Following OpenD4RT~\cite{li2026opend4rt}, we attach the D4RT cross-attention decoder~\cite{zhang2026efficiently}, train on the OpenD4RT mixture, and evaluate world-coordinate 3D tracking~\cite{zhang2026efficiently,feng2025st4rtrack}. Every track visible in the first frame is queried and evaluated in all frames in the first camera frame with TAPVid-3D APD~\cite{koppula2024tapvid3d} on one 16-frame clip per video of ADT, Panoptic Studio (PS), and DriveTrack. On DriveTrack, we report results using ground-truth intrinsics following~\cite{koppula2024tapvid3d,zhang2026efficiently}, where focal-length ambiguity under a narrow field of view yields near-zero accuracy ($\text{APD} < 0.01$) without intrinsics for all backbones.

\paragraph{Results.}
\cref{tab:ssl_frozen} shows that our 475M model ranks first on 11 of 14 benchmarks and second on two, despite having less than half the parameters of the 1B VideoMAE~V2-g and V-JEPA~2.1-g (see supplementary Fig.~4).
Our largest transfer gains appear on domains covered by unlabeled pretraining, such as MVS-Synth pose and TAv2 flow.
On video depth, our model ranks a close second on ScanNet and TUM behind V-JEPA~2.1, as depth estimation relies heavily on monocular semantic priors (reflected by the strong single-frame DINOv2).
On 3D tracking, our model ranks first on ADT and DriveTrack but trails V-JEPA~2.1 on PS, as PS is recorded in a studio dome with static cameras whereas our pretraining data consists mainly of moving-cameras.

\subsection{SOTA comparison and OOD generalization}
\label{sec:exp_sota}

\subsubsection{Optical flow}
\label{sec:exp_two_view}
Isolating methodological gains against SOTA supervised models is challenging, as performance is often confounded by labeled data scale.
Since our pretraining reconstructs a target frame by attending to corresponding source regions, it directly learns dense two-view correspondence without labels, allowing us to evaluate labeled data efficiency on optical flow---testing whether initializing from our backbone improves accuracy under matched supervision or approaches SOTA models trained on far more labeled data.

\paragraph{Evaluation protocol.}
We follow the zero-shot evaluation protocol of UFM~\cite{zhang2025ufm} on Sintel Final~\cite{butler2012naturalistic}, resizing inputs to $560\times420$ and reporting end-point error (EPE) on covisible pixels at native resolution.
Our two-view backbone shares the same DINOv2 ViT-L encoder and 12-layer transformer depth as UFM, differing only in using alternating attention with 3D RoPE instead of global-only attention with a view embedding.
Following UFM, we attach two DPT heads~\cite{ranftl2021vision} for flow and covisibility and fine-tune on UFM's five optical-flow datasets~\cite{mayer2016large,dosovitskiy2015flownet,mehl2023spring,kondermann2016hci}.
As a controlled baseline without our pretraining, \emph{UFM-OF} trains our exact architecture with the same recipe, starting from UFM's initialization (pretrained DINOv2 with a randomly initialized IDM).

\paragraph{Results.}
As shown in \cref{tab:flow_data_efficiency}, with the same network, data, and schedule, initializing from our pretrained model reduces UFM-OF error by 29\% on Sintel Final (and by 42\% on Sintel Clean; see supplementary Sec.~9), approaching UFM-Full despite $444\times$ fewer labeled pairs and outperforming all other baselines by a clear margin.

\subsubsection{Camera pose estimation}
\label{sec:exp_multi_frame}

Evaluating out-of-distribution (OOD) performance against SOTA supervised geometry foundation models is similarly nontrivial, as their training mixtures already include nearly all public datasets with dense 3D or 4D annotations from SfM, LiDAR, or synthetic rendering.
Acquiring such dense 3D or 4D ground truth on challenging real-world videos for OOD evaluation is difficult, especially in dynamic scenes.
On the other hand, accurate ground-truth camera trajectories can be readily obtained in challenging real-world domains, such as via robot arm kinematics on wrist-mounted cameras (DROID~\cite{khazatsky2024droid} and RH20T~\cite{fang2024rh20t}) or wearable motion-capture tracking in egocentric manipulation (EgoDemo~\cite{lightwheel2026egosuite}).
This makes multi-frame camera pose estimation an ideal testbed for clean OOD evaluation alongside standard in-distribution benchmarks (\cref{tab:pose}).

\paragraph{Evaluation protocol.}
We use the pose head of \cref{sec:exp_ssl}, replacing linear fusion with DPT fusion and two self-attention layers over the fused tokens before the decoder.
We train for 20k steps with the backbone frozen and fine-tune for 10k.
For in-distribution evaluation, we follow $\pi^3$~\cite{wang2026pi} on Sintel, ScanNet, and RE10K~\cite{zhou2018stereo}.
For OOD evaluation on DROID, EgoDemo, and RH20T, we evaluate on non-overlapping 16-frame clips at $0.2\text{ s}$ from held-out episodes (see supplementary Sec.~8 for full details).

\paragraph{Results.}
As shown in \cref{tab:pose}, our model achieves comparable results on the in-distribution benchmarks, while achieving the lowest ATE and RPE-T across all three OOD benchmarks, outperforming all baselines including VGGT-$\Omega$~\cite{wang2026vggt} and $\pi^3$.
\cref{fig:pose_qual} compares the predicted wrist-camera trajectories qualitatively: under fast wrist motion and close-up manipulation, $\pi^3$ and VGGT-$\Omega$ suffer from noticeable drift and jitter, whereas our model produces smooth trajectories that closely follow the ground truth.
Notably, our supervised training cost is substantially lower than that of competing methods, requiring only 38 hours on 32 GPUs compared with 10 days on 128 GPUs for VGGT-$\Omega$.

\subsection{Ablation studies} %
\label{sec:exp_ablation}
\begin{table}[!t]
\centering
\caption{\textbf{Ablation of the forward dynamics model design.} We evaluate appearance-free KQ attention (\texttt{KQ}) and asymmetric latent spaces (\texttt{Asym.}) under two-frame ($T=2$) and multi-frame ($T=16$) pretraining. To directly evaluate the bottleneck representation, task probes take only the frozen post-bottleneck latent tokens.}
\label{tab:ablation}
\footnotesize
\setlength{\tabcolsep}{3.0pt}
\resizebox{\linewidth}{!}{%
\begin{tabular}{@{}clcccccccc@{}}
\toprule
& & & & \multicolumn{3}{c}{Pose AUC@30~$\uparrow$} & \multicolumn{3}{c}{Flow EPE~$\downarrow$} \\
\cmidrule(lr){5-7} \cmidrule(l){8-10}
$T$ & Method & KQ & Asym. & TAv2 & MVS & DL3DV & PO & TAv2 & DR \\
\midrule
\multirow{5}{*}{2}  & No pretraining    & --         & --         & 5.65 & 2.98 & 4.59 & \bestc 6.59 & 34.8 & 3.41 \\
                    & w/o both          & $\times$   & $\times$   & 6.14 & 3.64 & 8.51 & 16.6 & 48.7 & 4.26 \\
                    & w/o asym.\ latent & \checkmark & $\times$   & \secondc 32.0 & \secondc 12.7 & \secondc 38.9 & \secondc 7.03 & \secondc 18.6 & 3.04 \\
                    & w/o app.-free KQ  & $\times$   & \checkmark & 14.4 & 5.89 & 19.5 & 13.2 & 40.1 & \secondc 2.63 \\
                    & \ourmethod        & \checkmark & \checkmark & \bestc 36.7 & \bestc 14.4 & \bestc 45.2 & \secondc 7.03 & \bestc 9.44 & \bestc 2.50 \\
\midrule
\multirow{5}{*}{16} & No pretraining    & --         & --         & 5.42 & 5.97 & 3.31 & 8.71 & 47.9 & 5.34 \\
                    & w/o both          & $\times$   & $\times$   & 5.90 & 3.74 & 7.89 & 17.9 & 49.4 & 4.45 \\
                    & w/o asym.\ latent & \checkmark & $\times$   & \secondc 37.5 & \secondc 13.1 & \secondc 36.4 & \bestc 6.83 & \secondc 17.9 & 2.82 \\
                    & w/o app.-free KQ  & $\times$   & \checkmark & 20.8 & 5.73 & 31.7 & 12.4 & 39.5 & \secondc 2.41 \\
                    & \ourmethod        & \checkmark & \checkmark & \bestc 45.0 & \bestc 16.1 & \bestc 46.7 & \secondc 7.15 & \bestc 10.5 & \bestc 2.38 \\
\bottomrule
\end{tabular}}
\end{table}

\begin{table}[!t]
\centering
\caption{\textbf{Ablation of cross-attention keys in the forward dynamics model.}
We compare source RGB keys, sinusoidal 2D positional encodings, and our constant learnable key with 2D RoPE, which achieves the best accuracy across all benchmarks.}
\label{tab:ablation_key}
\small
\setlength{\tabcolsep}{4pt}
\resizebox{\linewidth}{!}{%
\begin{tabular}{@{}lcccccc@{}}
\toprule
& \multicolumn{3}{c}{Pose AUC@30~$\uparrow$} & \multicolumn{3}{c}{Flow EPE~$\downarrow$} \\
\cmidrule(lr){2-4} \cmidrule(l){5-7}
Key & TAv2 & MVS & DL3DV & PO & TAv2 & DR \\
\midrule
Image (RGB)                 & 14.3 & 5.83 & 11.9 & 17.6 & 49.2 & \secondc 3.47 \\
Coordinate (sin/cos)        & \secondc 32.9 & \secondc 11.9 & \secondc 39.5 & \secondc 14.3 & \secondc 30.4 & 3.83 \\
\midrule
\ourmethod                  & \bestc 36.7 & \bestc 14.4 & \bestc 45.2 & \bestc 7.03 & \bestc 9.44 & \bestc 2.50 \\
\bottomrule
\end{tabular}}
\end{table}

\begin{table}[!t]
\centering
\caption{\textbf{Scaling pretraining data and model size.} We report camera-pose ATE in cm ($\downarrow$) on 16-frame clips with the pretrained backbone frozen or fine-tuned with the pose head.}
\label{tab:scaling}
\small
\setlength{\tabcolsep}{4.2pt}
\resizebox{\linewidth}{!}{%
\begin{tabular}{lccccc}
\toprule
 & \multicolumn{2}{c}{In-distribution} & \multicolumn{3}{c}{Out-of-distribution} \\
\cmidrule(lr){2-3} \cmidrule(lr){4-6}
Pretraining data & ScanNet & TUM & Ego-head & Ego-wrist & DROID \\
\midrule
\multicolumn{6}{l}{\emph{163M backbone (frozen)}} \\
Base               & 2.16 & 1.56 & 2.04 & 3.22 & 1.95 \\
\midrule
\multicolumn{6}{l}{\emph{475M backbone (frozen)}} \\
Base               & 2.02 & 1.41 & 2.02 & 3.34 & 1.99 \\
+ Navigation       & 1.90 & 1.37 & 1.58 & 3.14 & 1.84 \\
+ Head-mounted     & 1.84 & \second{1.21} & 0.99 & 2.92 & 1.53 \\
+ Wrist-mounted    & \second{1.81} & 1.22 & \second{0.80} & \second{2.22} & \second{1.13} \\
\midrule
\multicolumn{6}{l}{\emph{911M backbone (frozen)}} \\
All data           & \first{1.80} & \first{1.18} & \first{0.73} & \first{2.21} & \first{1.09} \\
\specialrule{\lightrulewidth}{\aboverulesep}{0pt}
\rowcolor{gray!12}\multicolumn{6}{l}{\rule{0pt}{2.4ex}\emph{475M backbone (fine-tuned)}} \\
\rowcolor{gray!12}All data           & 1.57 & 0.84 & 0.74 & 1.74 & 0.97\rule[-0.9ex]{0pt}{0pt} \\
\specialrule{\heavyrulewidth}{0pt}{0pt}
\end{tabular}}
\vspace{-8pt}
\end{table}

\begin{table*}[t]
\centering
\caption{\textbf{Open-loop and pseudo-closed-loop end-to-end driving.} Left: WOD-E2E test, ADE ($\downarrow$, m) at 3\,s and 5\,s and Rater Feedback Score (RFS, $\uparrow$). Right: NAVSIM v1.1 navtest, PDMS ($\uparrow$) and its components no collision (NC), drivable area compliance (DAC), ego progress (EP) and time-to-collision (TTC). Qwen-Drive-1.0: SFT with reasoning. Params: total parameters; $^*$base VLM size only.}
\label{tab:driving}
\small
\setlength{\tabcolsep}{0pt}
\begin{tabular*}{\dimexpr(\textwidth-\columnsep)/2\relax}[t]{@{\extracolsep{\fill}}lcccc@{}}
\toprule
\multicolumn{5}{c}{\textbf{WOD-E2E} (test)} \\
\midrule
Method & Params & ADE@3s & ADE@5s & RFS \\
\midrule
\multicolumn{5}{@{}l}{\textit{Conventional end-to-end}} \\
Swin-Trajectory~\cite{park2025swin}                  & 36M    & 1.21 & 2.81 & 7.54 \\
DiffusionLTF~\cite{nguyen2025open}                     & 60M    & 1.36 & 2.89 & 7.72 \\
UniPlan~\cite{liao2025diffusiondrive}                          & 60M    & 1.31 & 2.99 & \second{7.78} \\
\midrule
\multicolumn{5}{@{}l}{\textit{VLM-based}} \\
LightEMMA~\cite{qiao2025lightemma}                        & 8B$^*$ & 1.71 & 3.74 & 6.52 \\[\dimexpr(\aboverulesep+\lightrulewidth+\belowrulesep)/5\relax]
NaiveEMMA~\cite{xu2026wod}                        & 3B     & 1.32 & 3.02 & 7.53 \\[\dimexpr(\aboverulesep+\lightrulewidth+\belowrulesep)/5\relax]
dVLM-AD~\cite{ma2026dvlm}                          & 8B$^*$ & 1.29 & 3.02 & 7.63 \\[\dimexpr(\aboverulesep+\lightrulewidth+\belowrulesep)/5\relax]
HMVLM~\cite{wang2025hmvlm}                            & 3B     & 1.33 & 3.07 & 7.74 \\[\dimexpr(\aboverulesep+\lightrulewidth+\belowrulesep)/5\relax]
MindVLA-U1~\cite{huang2026mindvla}                       & 2B$^*$ & \first{1.16} & \second{2.67} & 7.77 \\[\dimexpr(\aboverulesep+\lightrulewidth+\belowrulesep)/5\relax]
Qwen-Drive-1.0~\cite{zhou2026qwen}                   & 5B     & \second{1.19} & \first{2.65} & \second{7.78} \\
\midrule
\oursrow \ourmethod            & 540M   & 1.23 & 2.77 & \first{7.84} \\
\bottomrule
\end{tabular*}\hfill%
\begin{tabular*}{\dimexpr(\textwidth-\columnsep)/2\relax}[t]{@{\extracolsep{\fill}}lcccccc@{}}
\toprule
\multicolumn{7}{c}{\textbf{NAVSIM v1.1} (navtest)} \\
\midrule
Method & Params & NC & DAC & EP & TTC & PDMS \\
\midrule
\multicolumn{7}{@{}l}{\textit{Conventional end-to-end}} \\
TransFuser~\cite{chitta2022transfuser}                                  & 56M    & 97.7 & 92.8 & 79.2 & 92.8 & 84.0 \\
DiffusionDrive~\cite{liao2025diffusiondrive}                              & 60M    & 98.2 & 96.2 & 82.2 & 94.7 & 88.1 \\
Epona~\cite{zhang2025epona}                                       & 2.5B   & 97.9 & 95.1 & 80.4 & 93.8 & 86.2 \\
\midrule
\multicolumn{7}{@{}l}{\textit{VLM-based}} \\
ReCogDrive~\cite{li2026recogdrive}                                  & 8B     & 98.3 & 95.1 & 81.1 & 94.3 & 86.8 \\
AutoVLA~\cite{zhou2026autovla}                                     & 3B$^*$ & 96.9 & 92.4 & 75.8 & 88.1 & 80.5 \\
Qwen-Drive-1.0~\cite{zhou2026qwen}                              & 5B     & 98.4 & \second{96.6} & 82.4 & 94.7 & 88.2 \\
\midrule
\multicolumn{7}{@{}l}{\textit{Geometry foundation model-based}} \\
VGGDrive~\cite{wang2026vggdrive}                                    & 7B$^*$ & \second{98.6} & 96.3 & \second{82.9} & \second{95.6} & \second{88.8} \\
LFG~\cite{strong2026lfg}                                         & 1.5B   & 98.2 & 93.7 & 79.1 & 94.4 & 85.2 \\
\midrule
\oursrow \ourmethod                       & 540M   & \first{99.1} & \first{97.2} & \first{83.7} & \first{96.3} & \first{90.0} \\
\bottomrule
\end{tabular*}
\vspace{-8pt}
\end{table*}

We conduct ablation studies to evaluate our core designs for preventing appearance leakage (\cref{tab:ablation,tab:ablation_key}), and analyze how the learned representation scales with model capacity, unlabeled video data, and downstream fine-tuning (\cref{tab:scaling}).

\paragraph{Appearance leakage.}
To save compute, we conduct these ablations with a 163M model (frozen DINOv2-B and an 8-layer, 512-channel IDM) pretrained on the Base data mix (\cref{tab:scaling}) on 2 nodes for 50k steps, probing only the frozen post-bottleneck latent tokens on camera pose (trained on TAv2) and optical flow (trained on PO) following \cref{sec:exp_ssl} (\cref{tab:ablation,tab:ablation_key}).
\cref{tab:ablation} shows that both appearance-free KQ attention (\texttt{KQ}) and asymmetric latent spaces (\texttt{Asym.}) are essential at both $T=2$ and $T=16$: removing either degrades both tasks, and removing both (\emph{w/o both}) collapses pretraining completely.
\cref{tab:ablation_key} further confirms that in appearance-free KQ attention, RGB keys fail because the forward dynamics model can match appearance on its own, while sinusoidal coordinate keys underperform our translation-invariant shared key with 2D RoPE.
In the \emph{No pretraining} baseline (\cref{tab:ablation}), the inverse dynamics model is trained directly on each downstream task with the probe using frozen DINOv2 features.
For optical flow, this learns to match DINOv2 features across frames: relying on appearance cues yields the lowest in-domain error on PointOdyssey, but fails to generalize to unseen domains (TAv2 and DR), whereas our appearance-free latent bottleneck generalizes across domains.

\paragraph{Scaling model size, pretraining data, and fine-tuning.}
\cref{tab:scaling} evaluates how our representation scales with model capacity and unlabeled video data, as well as the effect of downstream fine-tuning.
First, scaling the frozen backbone from 163M (DINOv2-B with an 8-layer, 512-channel IDM) to our default 475M model (DINOv2-L with a 12-layer, 768-channel IDM) and further to 911M (expanding the IDM to 24 layers and 1024 channels) consistently improves pose accuracy across benchmarks.
Second, starting from the Base pretraining mix (driving, SpatialVID, and 3D datasets), progressively adding unlabeled navigation (Sekai and YouTube tours), head-mounted (EgoStandard and SSv2), and wrist-mounted (EgoPro and DROID) videos yields substantial gains on the corresponding target domains (\eg, head-mounted videos for Ego-head and wrist-mounted videos for Ego-wrist and DROID) without any additional pose supervision.
Finally, jointly fine-tuning the pretrained backbone (bottom row) further improves accuracy on both in- and out-of-distribution benchmarks, showing that it does not overfit to the labeled training distribution or degrade pretrained OOD priors.

\subsection{End-to-end autonomous driving}
\label{sec:exp_driving}
To evaluate whether our learned geometry and motion representations transfer to physical AI decision-making, we attach a planner head to predict the ego vehicle's future trajectory in end-to-end autonomous driving.
To isolate representation quality, we compare all methods without reinforcement learning or multi-trajectory scoring (\cref{tab:driving}) on two public benchmarks: the WOD-E2E test split~\cite{xu2026wod} using Rater Feedback Score (RFS), and the NAVSIM v1.1 navtest split~\cite{dauner2024navsim} using Predictive Driver Model Score (PDMS).

\paragraph{Evaluation protocol.}
Both benchmarks use three cameras (front, front-left, and front-right).
Since pretraining (\cref{sec:method_transfer}) uses the front camera, we first adapt our backbone for 20k steps on all three cameras of our in-house driving videos with the same self-supervised objective, then attach a transformer planner head that aggregates the fused tokens across cameras with ego status and the driving command to regress a trajectory.
On WOD-E2E (6 frames at $0.2\text{ s}$), we freeze the backbone and train only the head; on NAVSIM (4 frames at $0.5\text{ s}$), we fine-tune the IDM and head.

\paragraph{Results.}
\cref{tab:driving} shows that our model with only 540M parameters achieves the highest RFS on WOD-E2E (7.84) and the best score on every metric on NAVSIM (90.0 PDMS), outperforming 2B--8B VLM-based planners.
More importantly, our model also surpasses geometry foundation model-based planners such as VGGDrive~\cite{wang2026vggdrive} (7B VLM with frozen VGGT~\cite{wang2025vggt}) and LFG~\cite{strong2026lfg}, demonstrating the advantage of learning geometry and motion representations directly from abundant unlabeled driving videos over relying on 3D-supervised geometry models.

\section{Conclusion}
\label{sec:conclusion}

We introduced Latent Attention Models, a self-supervised framework that learns geometry- and motion-focused representations from unlabeled videos by encoding cross-frame attention maps into spatiotemporal latent tokens while preventing appearance leakage via asymmetric latent spaces and appearance-free KQ attention.
Across diverse geometry, correspondence, tracking, and autonomous driving benchmarks, our approach outperforms leading self-supervised encoders and achieves strong data efficiency and out-of-distribution generalization compared with supervised geometry foundation models.
A current limitation is that our forward dynamics model reconstructs each target frame from a single source frame; future work will extend it to multi-frame reconstruction to handle occlusions and long-horizon motion.

\paragraph{Acknowledgments.}
We thank Anner de Jong for helping build the infrastructure for training on internet-scale video.

{
    \small
    \bibliographystyle{ieeenat_fullname}
    \bibliography{main}
}

\clearpage
\setcounter{arxivpage}{\value{page}}
\clearpage
\setcounter{page}{1}
\maketitlesupplementary

This supplementary material provides the remaining pretraining and evaluation details and additional experimental results.
Please also refer to the accompanying video (\texttt{supp\_video.mp4}) for a detailed overview of our latent attention model and qualitative results across downstream geometric tasks.

\section{Pretraining data}
\label{sec:supp_data}
\begin{table*}[t]
\centering
\caption{\textbf{Pretraining data.}
Our latent attention model is pretrained on 26 video sources using only their RGB frames and timestamps.
Ranks: number of the 128 GPUs that draw clips from the source; each GPU draws four clips per step, so Share is the fraction of clips in every training batch.
The eight smallest 3D sources (\textsuperscript{*}) share two GPUs, with each batch drawn from a single source sampled in proportion to its number of training frames.
Stride: range from which one frame stride is sampled uniformly per clip.}
\label{tab:pretrain_data}
\small
\setlength{\tabcolsep}{5pt}
\begin{tabular}{@{}lllccr@{}}
\toprule
Domain & Dataset & Type & Stride (s) & Ranks & Share (\%) \\
\midrule
\multirow{2}{*}{Driving}
 & In-house driving, calibrated (front camera) & Real & 0.1--0.3 & 22 & 17.2 \\
 & In-house driving, uncalibrated (front camera) & Real & 0.1--0.3 & 6 & 4.7 \\
\midrule
\multirow{5}{*}{Navigation and exploration}
 & SpatialVID~\cite{wang2025spatialvid} & Real & 0.1--0.3 & 19 & 14.8 \\
 & Sekai~\cite{li2025sekai} & Real & 0.1--0.3 & 19 & 14.8 \\
 & Real-estate tours (YouTube) & Real & 0.1--0.3 & 8 & 6.3 \\
 & Urban exploration (YouTube) & Real & 0.1--0.3 & 8 & 6.3 \\
 & Walking tours (YouTube) & Real & 0.1--0.3 & 8 & 6.3 \\
\midrule
\multirow{4}{*}{\shortstack[l]{Egocentric, manipulation\\and action}}
 & EgoStandard~\cite{lightwheel2026egosuite} & Real & 0.1--0.3 & 14 & 10.9 \\
 & EgoPro~\cite{lightwheel2026egosuite} & Real & 0.1--0.3 & 6 & 4.7 \\
 & DROID~\cite{khazatsky2024droid} & Real & 0.07--0.3 & 3 & 2.3 \\
 & Something-Something v2~\cite{goyal2017something} & Real & 0.08--0.33 & 3 & 2.3 \\
\midrule
\multirow{15}{*}{3D scenes and objects}
 & TartanAir v2~\cite{wang2020tartanair} & Synthetic & 0.1--0.2 & 1 & 0.8 \\
 & SynthVerse~\cite{zhao2026synthverse} & Synthetic & 0.1--0.5 & 2 & 1.6 \\
 & ScanNet v2~\cite{dai2017scannet} & Real & 0.07--0.2 & 1 & 0.8 \\
 & BEDLAM~\cite{black2023bedlam} & Synthetic & 0.03--0.5 & 1 & 0.8 \\
 & BEDLAM2~\cite{tesch2025bedlam2} & Synthetic & 0.03--0.5 & 2 & 1.6 \\
 & OmniWorld-Game~\cite{zhou2025omniworld} & Synthetic & 0.03--0.5 & 1 & 0.8 \\
 & WildRGB-D~\cite{xia2024rgbd} & Real & 0.07--0.2 & 2 & 1.6 \\
 & Mid-Air\textsuperscript{*}~\cite{fonder2019midair} & Synthetic & 0.08--0.2 & \multirow{8}{*}{2} & 0.42 \\
 & Aria Digital Twin\textsuperscript{*}~\cite{pan2023aria} & Real & 0.13--0.2 & & 0.31 \\
 & EDEN\textsuperscript{*}~\cite{le2021eden} & Synthetic & 0.1--0.2 & & 0.31 \\
 & PointOdyssey\textsuperscript{*}~\cite{zheng2023pointodyssey} & Synthetic & 0.15--0.3 & & 0.20 \\
 & Dynamic Replica\textsuperscript{*}~\cite{karaev2023dynamicstereo} & Synthetic & 0.25--0.5 & & 0.15 \\
 & Kubric MOVi-F\textsuperscript{*}~\cite{greff2022kubric} & Synthetic & 0.08 & & 0.14 \\
 & Virtual KITTI 2\textsuperscript{*}~\cite{cabon2020virtual} & Synthetic & 0.3--0.6 & & 0.02 \\
 & MVS-Synth\textsuperscript{*}~\cite{huang2018deepmvs} & Synthetic & 0.1--0.2 & & 0.01 \\
\midrule
\multicolumn{4}{@{}l}{Total} & 128 & 100.0 \\
\bottomrule
\end{tabular}
\end{table*}

\cref{tab:pretrain_data} summarizes the 26 video sources across four domains used to pretrain our latent attention model (Sec.~3.3).
During pretraining, we use only the raw RGB frames and their timestamps; the depth, camera pose, intrinsics, optical flow, and point-track annotations provided by several of the 3D datasets are never used.

\paragraph{Sampling.}
Each of the 128 GPUs is assigned to one data source and draws batches of four clips per step, so a source's share of every training batch equals its share of GPUs (\cref{tab:pretrain_data}).
Driving and navigation videos account for the majority of each batch (70.3\%), followed by egocentric, manipulation, and action videos (20.3\%), and 3D scene and object datasets (9.4\%).
The eight smallest 3D datasets share two GPUs, with each batch drawn from a single dataset sampled in proportion to its number of training frames so that all eight datasets are replayed at a similar rate.
For each clip, we sample a frame stride uniformly from the source's stride range and extract $T$ frames at that stride.

\paragraph{Pre-processing.}
Calibrated driving videos are undistorted to a pinhole camera model using the provided intrinsics, while all other sources are used as recorded.
Frames are resized and cropped to one of the five aspect-ratio canvases of stage~1 (Sec.~3.3); the canvas aspect ratio is sampled once per step and shared across all GPUs.

\paragraph{Two-view pretraining.}
For two-view correspondence tasks (Sec.~4.2.1 and \cref{sec:supp_flow}), we pretrain a two-frame ($T = 2$) model for 80k steps on 32 H100 GPUs (16 clips per GPU, batch size 512) with frame strides sampled uniformly from $0.04$--$0.2\text{ s}$.
Following UFM~\cite{zhang2025ufm}, the longest side is fixed to $560\text{ px}$ across six aspect-ratio canvases ($560\times\{420, 364, 308, 280, 238, 168\}$, including $560\times 238$ for the $2.35{:}1$ aspect ratio of Sintel); at each step, all GPUs either map each video to its closest native canvas with minimal cropping (probability $0.5$) or sample one shared canvas.
This model is pretrained on a 21-source subset of \cref{tab:pretrain_data} spanning driving and street scenes (calibrated in-house driving, Virtual KITTI~2, and MVS-Synth), synthetic dynamic scenes (Kubric, PointOdyssey, Dynamic Replica, BEDLAM, BEDLAM2, SynthVerse, and OmniWorld-Game), navigation and wide-baseline videos (SpatialVID, Sekai, TartanAir~v2, and the YouTube real-estate, urban exploration, and walking-tour collections), and 3D indoor and outdoor scenes (ScanNet~v2, WildRGB-D, Aria Digital Twin, EDEN, and Mid-Air).

\section{Comparison with video generation and latent action models}
\label{sec:supp_videogen}
\begin{table}[t]
\centering
\caption{\textbf{Camera pose comparison with latent action and video generation models} on the benchmark of Tab.~1 (all-pairs $\text{AUC@30}\uparrow$). Pose training uses TartanAir~v2 (TAv2$^\dagger$) only for 20k steps: LA-Pose and \ourmethod keep the pretrained backbone frozen and train only the pose probe head, whereas Wan2.2-TI2V-5B~\cite{wan2025wan} fine-tunes all 5B backbone weights following GenCeption~\cite{wang2026genception}.}
\label{tab:videogen_lapose}
\small
\setlength{\tabcolsep}{2.2pt}
\begin{tabular}{@{}llccc@{}}
\toprule
& & \multicolumn{3}{c}{Pose AUC@30~$\uparrow$} \\
\cmidrule(l){3-5}
Method & Backbone & TAv2$^\dagger$ & MVS & DL3DV \\
\midrule
LA-Pose~\cite{wang2026lapose} & Frozen & 77.0 & 26.7 & 73.1 \\
Wan2.2-TI2V-5B~\cite{wan2025wan,wang2026genception} & Full FT (5B) & \secondc 83.4 & \secondc 33.2 & \secondc 73.8 \\
\midrule
\oursrow \ourmethod & Frozen & \bestc 83.5 & \bestc 47.1 & \bestc 80.7 \\
\bottomrule
\end{tabular}
\end{table}

\cref{tab:videogen_lapose} compares our frozen backbone against a latent action model (LA-Pose~\cite{wang2026lapose}) and a video generation model (Wan2.2-TI2V-5B~\cite{wan2025wan}, adapted following GenCeption~\cite{wang2026genception}) on camera pose estimation (Sec.~4.1).
Following the camera-pose protocol in \cref{sec:supp_ssl_protocol}, all three models are trained on 16-frame clips from TartanAir~v2 (TAv2)~\cite{wang2020tartanair} for 20k steps (batch size 32) and evaluated on TAv2, MVS-Synth~\cite{huang2018deepmvs}, and DL3DV~\cite{ling2024dl3dv} using $\text{AUC@30}$.

\paragraph{Latent action model.}
To isolate the design difference between latent action and latent attention, we implement LA-Pose~\cite{wang2026lapose} under the same network architecture and pretraining setup as our model, replacing the 2D spatial grid of latent attention tokens with a single global latent action token per frame (Fig.~2, top).
Specifically, frozen DINOv2-L~\cite{oquab2023dinov2} features serve as the input to both the IDM and FDM; following LA-Pose, the FDM concatenates the single action token with the source frame's DINOv2 tokens and processes them through 16 self-attention layers to predict the target frame's DINOv2 features.
Under the same frozen-backbone evaluation protocol as Tab.~1, LA-Pose performs comparably to V-JEPA~2.1-L while trailing our latent attention model across all three benchmarks (\cref{tab:videogen_lapose}), as collapsing a frame transition into a single action vector entangles camera motion with camera-irrelevant factors such as appearance changes and local object motion, whereas our spatiotemporal latent attention array removes appearance information and spatially separates dense geometric correspondences.

\paragraph{Video generation model.}
Following GenCeption~\cite{wang2026genception}, repurposing a video diffusion generator for camera pose estimation requires fine-tuning the generative backbone end-to-end to predict a camera raymap video.
Specifically, we fine-tune all 5B DiT parameters of Wan2.2-TI2V-5B~\cite{wan2025wan} ($288\times 528$ resolution, learning rate $10^{-5}$) in the frozen Wan VAE latent space to regress the target raymap video, from which per-frame camera poses are decoded in a single forward pass at inference.
Even though Wan2.2-TI2V-5B fine-tunes all 5B parameters while our 475M backbone remains frozen, it only matches our model on the training domain (TAv2) and falls substantially behind on held-out MVS-Synth and DL3DV (\cref{tab:videogen_lapose}), as full fine-tuning in an appearance-entangled VAE space overfits to the visual statistics of the training domain.

\section{Evaluation details and qualitative results}
\label{sec:supp_ssl_protocol}
\begin{figure*}[t]
\centering
\includegraphics[width=\textwidth]{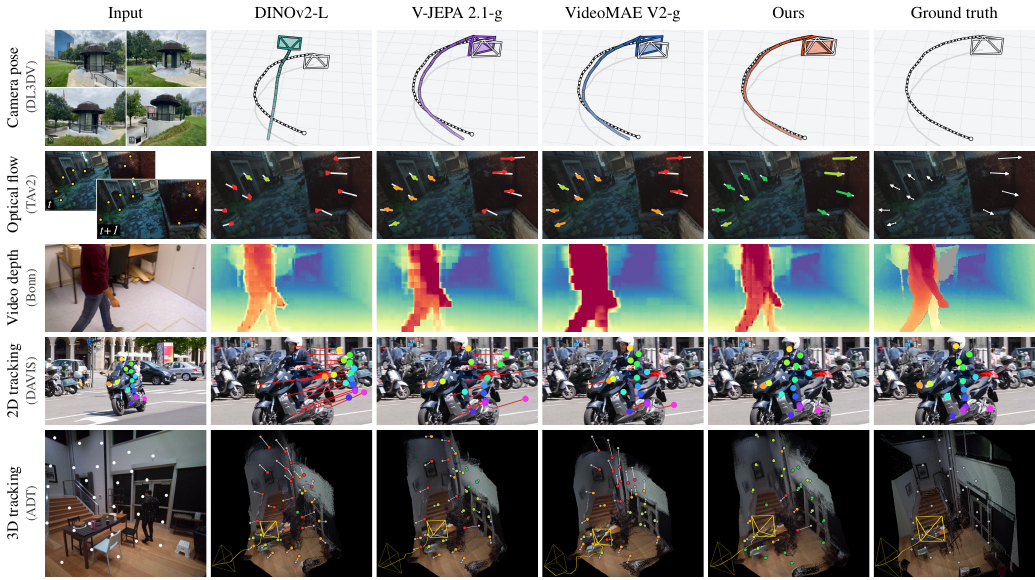}
\caption{\textbf{Qualitative comparison of frozen self-supervised representations.}
All backbones are frozen and use the same task probes as Tab.~1.
From top to bottom: Sim(3)-aligned camera trajectories vs.\ ground truth (dashed); predicted optical flow vectors colored by endpoint error (green to red, low to high) vs.\ ground truth (white); scale-aligned video depth maps; 2D point tracking from the first to last frame (red segments indicate error to ground truth); and 3D point tracking colored by 3D error (green to red) and linked to ground truth (gray).}
\label{fig:ssl_qual}
\end{figure*}

\cref{fig:ssl_qual} shows qualitative comparisons across all five tasks of the controlled SSL benchmark (Tab.~1), and we detail the corresponding evaluation protocols, probe architectures, and validation splits for Tabs.~1 and~3 below.

\paragraph{Common setup.}
In Tab.~1, every backbone is frozen and only the task head is trained.
All heads read four token streams: for external encoders, the blocks at $1/4$, $1/2$, and $3/4$ of the network depth and the final layer, each passed through the encoder's final normalization; for our model, IDM layers 3, 6, and 9 and the post-bottleneck tokens at layer 12 (for video depth, frozen DINOv2 tokens replace the post-bottleneck stream, as noted in Sec.~3.3).
Each stream is normalized with LayerNorm, linearly projected to 768 channels, concatenated, and fused to 768 channels, with a fixed 3D sinusoidal position embedding over time, height, and width added before the task head.
The input resolution follows each encoder's patch size: a $280\times518$ crop for DINOv2 and our model (patch size 14), a $288\times528$ crop for V-JEPA~2 and V-JEPA~2.1 (patch size 16; $320\times592$ for 2D tracking), and a $224\times224$ resize for VideoMAE and VideoMAE~V2, which use a fixed positional embedding table.
All probes are trained in bf16 on 8 H100 GPUs using AdamW with a 1k-step linear warmup and cosine decay to $10^{-6}$ for 20k steps (30k steps for 3D tracking).
Evaluation is strictly deterministic across all backbones using the fixed 16-frame validation windows described below.

\paragraph{Camera pose.}
The pose head initializes one learnable camera query per frame, shared across frames and distinguished by a temporal position encoding.
In each of its four transformer blocks, every camera query cross-attends to the patch tokens of its own frame, cross-attends to the patch tokens of all frames, and self-attends across the 16 camera queries, followed by an MLP.
Each query regresses the relative pose to the next frame and to the previous frame (translation vector and unit quaternion, supervised with an $L_1$ loss), yielding 15 forward and 15 backward relative poses per 16-frame window.
The probe is trained on TartanAir~v2 with a learning rate of $10^{-4}$ and batch size 32.
At inference, the 15 predicted forward relative poses of each 16-frame window are chained into a trajectory and all 120 frame pairs are scored with $\text{AUC@30}$ of $\max(\text{rotation error}, \text{translation-direction error})$.
For evaluation, TAv2 uses the first 16-frame window of each of the 144 validation trajectories, sampling every third frame; MVS-Synth uses all 24 validation sequences (100 frames each), partitioned into 48 non-overlapping windows sampling every third frame; and DL3DV uses the 130 benchmark scenes available in our data cache, partitioned into 661 non-overlapping windows sampling every fourth keyframe.
Neither MVS-Synth nor DL3DV is used to train the probe.

\paragraph{Optical flow.}
From the fused $T\times H_p\times W_p\times 768$ feature volume, two residual blocks of two $3\times3\times3$ convolutions followed by a $1\times1\times1$ convolution predict the forward and backward pixel displacements between neighboring frames at each patch.
The predicted displacement fields are bilinearly upsampled to the input resolution and supervised at sparse ground-truth correspondences (obtained from multi-frame point tracks or by chaining consecutive-frame ground-truth optical flows across the frame stride) using Barron's robust loss~\cite{barron2019general} ($\alpha=0.5$, $c=0.24$ on displacements normalized by image width).
The probe is trained on PointOdyssey (PO) with a learning rate of $10^{-4}$ and batch size 32.
We report mean forward and backward end-point error (EPE) at the ground-truth correspondences in pixels of the $280\times518$ reference canvas, rescaling predictions from other canvas sizes accordingly.
PO is evaluated on all 212 non-overlapping windows across the 14 validation sequences (sampling every eighth frame, averaged within each sequence and then across sequences); TAv2 uses the first window of each of the 143 validation trajectories with point tracks (sampling every third frame); and Dynamic Replica (DR) uses all 40 non-overlapping windows across the 20 left-camera validation sequences (sampling every eighth frame).

\paragraph{Video depth.}
Four global self-attention blocks (12 heads) process all fused tokens across the clip, and a linear layer followed by a softplus maps each token to per-pixel depth within its patch.
The probe is trained on ScanNet using 16-frame clips spaced $0.25\text{ s}$ apart (depth up to $10\text{ m}$) with the per-clip scale-invariant loss of $\pi^3$~\cite{wang2026pi}, a learning rate of $10^{-4}$, and batch size 32.
We report AbsRel after fitting one scale factor per 16-frame clip, with all predictions resampled to the $280\times518$ reference canvas.
ScanNet is evaluated on one clip per validation scene (208 scenes) starting from the first frame at $0.25\text{ s}$ spacing; Bonn uses the five evaluation sequences of $\pi^3$ at frames $0, 7, \dots, 105$; and TUM RGB-D uses the eight dynamic \emph{fr3 sitting} and \emph{walking} sequences partitioned into 64 non-overlapping windows sampling every seventh frame.

\paragraph{2D tracking.}
Four global self-attention blocks process all tokens in the clip, and six cross-attention blocks decode position-only track queries (one per query point) into a 2D pixel position and a visibility logit at every frame.
The probe is supervised with an $L_1$ loss on 2D positions and a binary cross-entropy loss on visibility (weighted by 0.1) across all frames after the query frame, and trained on SynthVerse (16 frames, 256 query points per clip) with a learning rate of $2\times10^{-4}$ and batch size 64.
At inference, we evaluate the first 16 frames of each TAP-Vid video under the query-first protocol, which queries each track at its first visible frame (for Kinetics, the 16-frame clip starts at the frame with the most visible tracks).
Inputs are resized to a $4{:}3$ canvas ($378\times504$ for patch-14 encoders, $384\times512$ for patch-16 encoders, and $224\times224$ for VideoMAE), predictions are mapped back to native resolution, and $\delta_{\text{avg}}$ is computed on the standard $256\times256$ evaluation grid across the 30 DAVIS and 1,144 Kinetics videos.

\begin{table}[t]
\centering
\caption{\textbf{Zero-shot optical flow on Sintel Clean.} We report end-point error (EPE, $\downarrow$) on covisible pixels of the Sintel training set at 560\,px inference following the UFM~\cite{zhang2025ufm} protocol (Tab.~2).
UFM-OF uses the identical architecture, labeled training data, and schedule as \ourmethod, starting from pretrained DINOv2 with a randomly initialized IDM. Baseline numbers are from UFM~\cite{zhang2025ufm}.}
\label{tab:dense_flow}
\small
\setlength{\tabcolsep}{8pt}
\begin{tabular}{@{}lrc@{}}
\toprule
Method & Labeled pairs & Sintel Clean EPE~$\downarrow$ \\
\midrule
FlowFormer~\cite{huang2022flowformer} & 42K      & 1.88 \\
UniMatch~\cite{xu2023unifying}        & 42K      & \first{0.60} \\
SEA-RAFT~\cite{wang2024sea}           & 1,000K   & \second{0.65} \\
RoMa~\cite{edstedt2024roma}           & 230,000K & 1.18 \\
UFM-Full~\cite{zhang2025ufm}          & 27,500K  & 0.79 \\
\midrule
UFM-OF                                & 62K      & 1.68 \\
\oursrow \ourmethod                   & 62K      & 0.99 \\
\bottomrule
\end{tabular}
\end{table}

\begin{table}[t]
\centering
\caption{\textbf{Stereo matching: comparison with cross-view completion pretraining.}
All models are fine-tuned on the same data under the CroCo-Stereo protocol~\cite{weinzaepfel2023croco}.
We report bad@1 (\%, $\downarrow$) on the held-out validation pairs of Middlebury (Md), ETH3D, and SceneFlow (SF clean / final).
Baseline numbers are from CroCo~v2~\cite{weinzaepfel2023croco}.}
\label{tab:stereo}
\small
\setlength{\tabcolsep}{4pt}
\begin{tabular}{@{}lcccc@{}}
\toprule
Pretraining & Md~$\downarrow$ & ETH3D~$\downarrow$ & SF (c)~$\downarrow$ & SF (f)~$\downarrow$ \\
\midrule
\multicolumn{5}{@{}l}{\emph{ViT-B encoder, small decoder}} \\
Random init.                                      & 87.5 & 5.42 & 24.6 & 24.6 \\
MAE~\cite{he2022masked} (encoder only)            & 35.8 & 1.68 & 8.6 & 8.8 \\
CroCo~\cite{weinzaepfel2022croco}                 & 26.3 & 1.82 & 6.7 & 7.0 \\
\midrule
\multicolumn{5}{@{}l}{\emph{ViT-L encoder, base decoder}} \\
Random init.                                      & 43.4 & 1.06 & 11.0 & 11.2 \\
CroCo v2~\cite{weinzaepfel2023croco}              & \first{15.5} & \second{0.38} & \second{5.0} & \second{5.3} \\
\midrule
\oursrow \ourmethod                               & \second{15.7} & \first{0.34} & \first{4.4} & \first{4.7} \\
\bottomrule
\end{tabular}
\end{table}

\paragraph{3D tracking.}
Following OpenD4RT~\cite{li2026opend4rt}, the fused 768-channel tokens pass through a memory mixer of six alternating frame-wise and global self-attention pairs and are projected to 1,280 channels, from which an 8-layer cross-attention decoder~\cite{zhang2026efficiently} regresses the 3D position of each query point in the first-frame camera coordinate system.
The probe is trained for 30k steps on the full OpenD4RT data mixture using 16-frame clips with 4,096 query points per clip, a learning rate of $10^{-4}$, and batch size 32.
We evaluate one 16-frame clip per video starting at the first frame, querying every track visible in the first frame and scoring predictions with the official TAPVid-3D APD metric~\cite{koppula2024tapvid3d} after per-clip median scale alignment.
ADT (1,946 videos) and Panoptic Studio (156 videos) sample every sixth frame; DriveTrack samples every second frame across the 961 validation clips whose first-frame tracks span at least 64 pixels and contain at least 32 query points.

\begin{table*}[t]
\centering
\caption{\textbf{Camera-coordinate 3D point tracking on TAPVid-3D~\cite{koppula2024tapvid3d} without ground-truth intrinsics}, following the evaluation protocol of D4RT~\cite{zhang2026efficiently} (Table~4). We report Average Jaccard (AJ, $\uparrow$), 3D position accuracy ($\text{APD}_{3D}$, $\uparrow$), and occlusion accuracy (OA, $\uparrow$) on DriveTrack, Aria Digital Twin (ADT), and Panoptic Studio (PStudio). Baseline numbers are from D4RT~\cite{zhang2026efficiently}. Cyan/orange denote best/second-best.}
\label{tab:supp_track3d_d4rt}
\small
\setlength{\tabcolsep}{7.5pt}
\begin{tabular}{@{}lccccccccc@{}}
\toprule
\multirow{2}{*}{Method} & \multicolumn{3}{c}{DriveTrack} & \multicolumn{3}{c}{ADT} & \multicolumn{3}{c}{PStudio} \\
\cmidrule(lr){2-4}\cmidrule(lr){5-7}\cmidrule(lr){8-10}
 & AJ~$\uparrow$ & $\text{APD}_{3D}$~$\uparrow$ & OA~$\uparrow$ & AJ~$\uparrow$ & $\text{APD}_{3D}$~$\uparrow$ & OA~$\uparrow$ & AJ~$\uparrow$ & $\text{APD}_{3D}$~$\uparrow$ & OA~$\uparrow$ \\
\midrule
CoTracker3~\cite{karaev2024cotracker3} + UniDepthV2~\cite{piccinelli2025unidepthv2} & 0.038 & 0.062 & 0.856 & 0.102 & 0.146 & \first{0.937} & \second{0.119} & \second{0.176} & \second{0.862} \\
CoTracker3~\cite{karaev2024cotracker3} + VGGT~\cite{wang2025vggt}                   & 0.129 & 0.189 & 0.856 & 0.132 & 0.190 & \first{0.937} & 0.045 & 0.070 & \second{0.862} \\
SpatialTrackerV2~\cite{xiao2025spatialtrackerv2}                                    & 0.064 & 0.100 & \second{0.865} & \second{0.260} & \second{0.342} & \second{0.936} & 0.097 & 0.152 & 0.805 \\
D4RT~\cite{zhang2026efficiently}                                                    & \first{0.257} & \first{0.345} & \first{0.875} & 0.240 & 0.319 & 0.926 & \first{0.138} & \first{0.186} & \first{0.897} \\
\midrule
\oursrow \ourmethod                                                                 & \second{0.178} & \second{0.254} & 0.857 & \first{0.317} & \first{0.408} & 0.871 & 0.063 & 0.103 & 0.742 \\
\bottomrule
\end{tabular}
\vspace{8pt}
\captionsetup{type=figure}
\includegraphics[width=\textwidth]{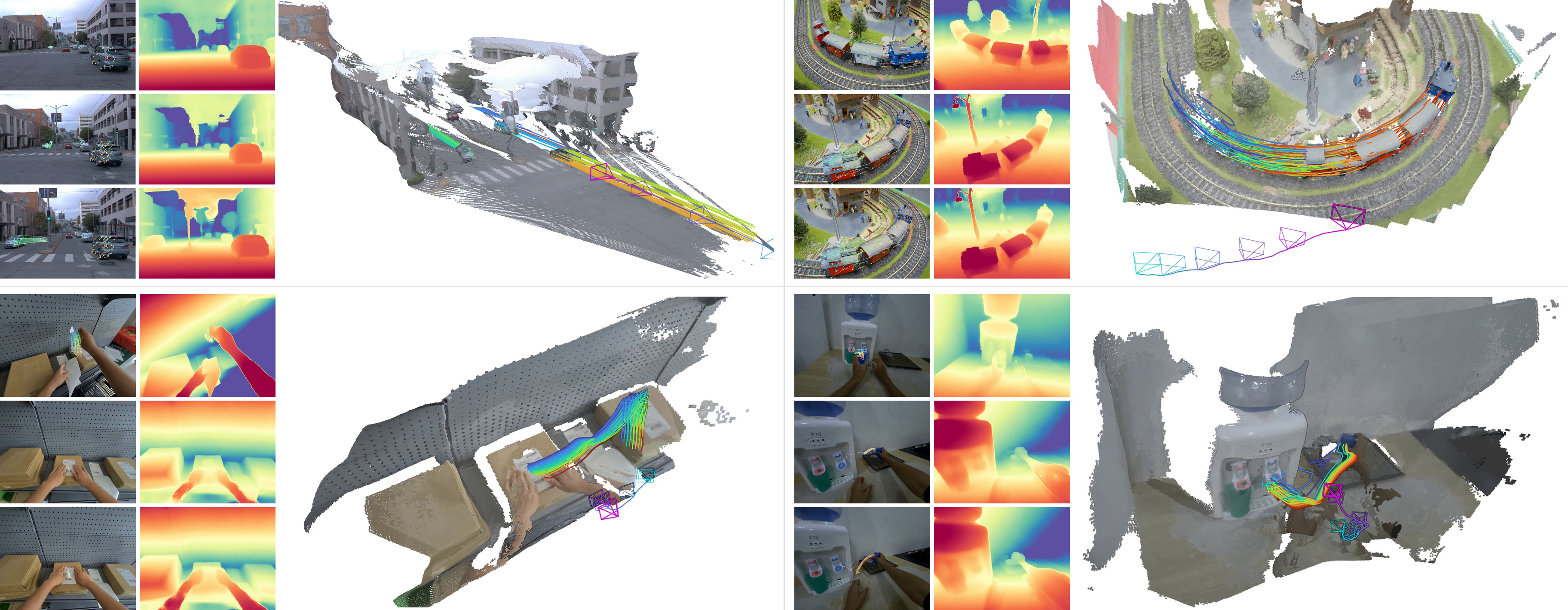}
\caption{\textbf{Qualitative 3D point tracking and scene reconstruction results.}
Across driving (top left), in-the-wild dynamic (top right), and egocentric manipulation scenes (bottom), each panel shows three input frames with 2D point tracks (left), predicted depth maps (middle), and the reconstructed 3D point cloud with 3D trajectories and camera poses (right).}
\label{fig:supp_track3d_qual}

\end{table*}

\paragraph{Out-of-distribution camera pose benchmarks.}
For the OOD camera pose evaluation in Tab.~3 (Sec.~4.2.2), we construct three benchmarks from held-out robot manipulation and egocentric episodes with ground-truth wrist-camera trajectories: 100 DROID~\cite{khazatsky2024droid} episodes spanning 13 laboratories, 98 EgoDemo~\cite{lightwheel2026egosuite} episodes from distinct bimanual tasks with both wrists, and all 211 eligible RH20T~\cite{fang2024rh20t} Franka episodes with complete wrist-camera video and tool-center-point (TCP) poses.
Each episode is partitioned into non-overlapping 16-frame clips sampled at $0.2\text{ s}$ intervals with at least $10\text{ cm}$ of camera travel, and metrics (Sim(3)-aligned ATE, RPE-T, and RPE-R) are averaged within each episode and then across episodes.

\section{Additional two-view correspondence results}
\label{sec:supp_flow}
\paragraph{Optical flow on Sintel Clean.}
\cref{tab:dense_flow} reports zero-shot optical flow results on Sintel Clean complementary to the Sintel Final evaluation in Tab.~2 (Sec.~4.2.1).
For both passes, we fine-tune for 50k steps (batch size 128) on the 62K labeled pairs of UFM's optical-flow subset using Barron's robust loss~\cite{barron2019general} and binary cross-entropy, with learning rates of $10^{-4}$ for the DPT heads, $2\times 10^{-5}$ for the IDM, and $5\times 10^{-6}$ for DINOv2 ($10^{-4}$ for the randomly initialized IDM in UFM-OF).
On Sintel Clean, our pretraining reduces the EPE of UFM-OF by 42\%, outperforming FlowFormer and RoMa and approaching UFM-Full (trained on $444\times$ more labeled pairs).
Unlike Sintel Final, the Clean pass has no motion blur, defocus, or atmospheric effects and mainly rewards sub-pixel precision, where methods that iteratively refine a local cost volume (UniMatch~\cite{xu2023unifying} and SEA-RAFT~\cite{wang2024sea}) remain more accurate than direct feed-forward regression, as also observed by UFM~\cite{zhang2025ufm}.

\paragraph{Stereo matching.}
Among self-supervised two-view pretraining methods, the closest to ours is cross-view completion (CroCo and CroCo~v2)~\cite{weinzaepfel2022croco,weinzaepfel2023croco}, which reconstructs a masked target view from an unmasked reference view of the same static scene, whereas our model learns dense correspondence from unlabeled video through an appearance-free cross-attention bottleneck.
To compare the two pretraining paradigms directly, we follow the exact CroCo-Stereo evaluation protocol~\cite{weinzaepfel2023croco}: we attach a DPT head~\cite{ranftl2021vision} that regresses disparity and confidence from the left-view DINOv2 tokens and IDM layers 6, 9, and 12, fine-tune on the CroCo-Stereo training mixture~\cite{li2022practical,mayer2016large,schops2017multi,scharstein2014high,ramirez2022open} with the same loss, augmentations, optimizer, and tiled inference, and report $\text{bad@1}$ (\%) on the held-out validation pairs of Middlebury, ETH3D, and SceneFlow.
As shown in \cref{tab:stereo}, our pretrained backbone outperforms CroCo~v2 on ETH3D and on both SceneFlow passes while performing on par on Middlebury, and improves substantially over MAE~\cite{he2022masked} and the original CroCo~\cite{weinzaepfel2022croco}.

\section{Additional 3D point tracking results}
\label{sec:supp_track3d}
To show that our pretrained weights can be directly adapted for competitive end-to-end 3D point tracking, we evaluate camera-coordinate 3D tracking on TAPVid-3D~\cite{koppula2024tapvid3d} without ground-truth camera intrinsics following the protocol of D4RT~\cite{zhang2026efficiently} (\cref{tab:supp_track3d_d4rt,fig:supp_track3d_qual}).
We pair our 911M pretrained backbone (Tab.~6) with a modified D4RT-style point-query cross-attention decoder~\cite{zhang2026efficiently} (which differs from D4RT in several architectural and training details) and fine-tune the model end-to-end at $448\times 448$ resolution on public 3D-labeled datasets alone (whereas D4RT additionally trains on proprietary labeled data) for 100k steps on 64 GPUs---substantially more compute-efficient than D4RT, which trains for 500k steps.
Consistent with our frozen-backbone observations in Sec.~4.1 (Tab.~1), our model performs strongly on ADT (surpassing D4RT and all other baselines) and DriveTrack (ranking second behind D4RT and outperforming all other methods by a wide margin), as egocentric and driving videos are well covered by our unlabeled pretraining data.
Conversely, our model trails on Panoptic Studio, which is captured by static cameras---a setting absent from our moving-camera pretraining distribution.

\section{Motion understanding}
\label{sec:supp_motion}
\begin{table}[h!]
\centering
\caption{\textbf{Motion understanding} with a frozen backbone and an attentive probe, following the evaluation protocol of V-JEPA~2~\cite{assran2025v}. We report top-1 accuracy (\%). Baseline numbers are from V-JEPA~2~\cite{assran2025v}.}
\label{tab:motion}
\small
\begin{tabular}{@{}lrcc@{}}
\toprule
Method & Param & SSv2~$\uparrow$ & Diving-48~$\uparrow$ \\
\midrule
SigLIP 2~\cite{tschannen2025siglip2}        & 1.2B  & 49.9 & 75.3 \\
DINOv2~\cite{oquab2023dinov2}               & 1.1B  & 50.7 & 82.5 \\
PE-Core-G~\cite{bolya2025perception}        & 1.9B  & 55.4 & 76.9 \\
VideoMAE V2-g~\cite{wang2023videomae}       & 1.0B  & 56.1 & --   \\
VideoPrism-g~\cite{zhao2024videoprism}      & 1.0B  & 68.5 & 71.3 \\
InternVideo2-1B~\cite{wang2024internvideo2} & 1.0B  & 69.7 & 86.4 \\
V-JEPA 2-L~\cite{assran2025v}               & 300M  & \second{73.7} & \second{89.0} \\
V-JEPA 2-g~\cite{assran2025v}               & 1.0B  & \first{75.3} & \first{90.1} \\
\midrule
\oursrow \ourmethod                   & 475M  & 65.6 & 84.9 \\
\bottomrule
\end{tabular}
\end{table}

Following the evaluation protocol of V-JEPA~2~\cite{assran2025v}, we evaluate action classification on Something-Something~v2 (SSv2)~\cite{goyal2017something} and Diving-48~\cite{li2018resound} by training a 4-block attentive probe on top of our frozen backbone (\cref{tab:motion}).
Because our pretraining objective and appearance-free KQ bottleneck (Sec.~3.2) are designed to capture fine-grained, patch-level geometric motion rather than high-level video semantics, our model trails semantic feature predictors such as V-JEPA~2 on semantic action classification.
Even so, the motion representations learned by our IDM improve substantially over the frozen DINOv2 backbone alone ($+14.9$ points on SSv2 and $+2.4$ points on Diving-48), and also outperform other image encoders (SigLIP~2 and PE-Core-G) and VideoMAE~V2-g ($+9.5$ points on SSv2).

\end{document}